\documentclass{article} 
\usepackage{iclr2027_conference,times}

\usepackage{amsmath,amsfonts,bm}

\def\eqref#1{equation~\ref{#1}}

\def\1{\bm{1}}

\DeclareMathAlphabet{\mathsfit}{\encodingdefault}{\sfdefault}{m}{sl}
\SetMathAlphabet{\mathsfit}{bold}{\encodingdefault}{\sfdefault}{bx}{n}

\usepackage{hyperref}
\hypersetup{colorlinks=true,linkcolor=blue,citecolor=blue,urlcolor=blue,pdfauthor={}}
\usepackage{url}

\title{DDMD-V: Distilling Uniform Discrete Diffusion Models into a One-Step Video Generator}

\author{Jinbin Bai, Yuanzhi Zhu, Zheng Lu, Aosong Feng, Zijian Zhou, Jason Li, Ming-Hsuan Yang \vspace{5pt} \\
National University of Singapore, \quad École Polytechnique, \quad University of California, Merced 
}

\usepackage{graphicx}
\usepackage{overpic}
\usepackage{booktabs} 
\usepackage{adjustbox}
\usepackage{makecell}
\usepackage{enumitem}
\usepackage{algorithm}
\usepackage{algpseudocode}

\usepackage{float}
\usepackage{marvosym}

\iclrfinalcopy 
\begin{document}

\maketitle

\begin{figure}[ht]
  \centering
  \includegraphics[width=\linewidth]{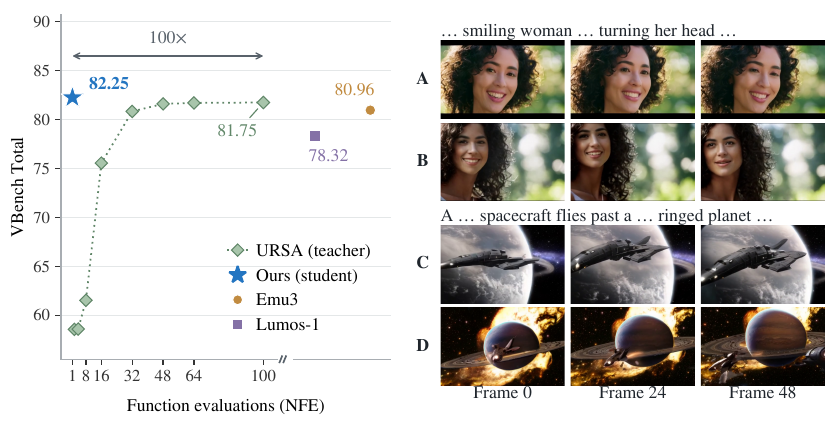}
    \caption{%
        Comparisons with the teacher.
        \textbf{\textit{Left:}} VBench score versus number of function evaluations (NFEs). Our \textbf{Discrete Distribution Matching Distillation for Video (DDMD-V)} achieves 82.25 VBench~\citep{huang2024vbench} Total with 1 NFE, compared with 81.75 for the URSA~\citep{deng2026ursa} teacher at 100 NFEs. Lumos-1 and Emu3 use reported scores from their respective evaluation protocols~\citep{yuan2025lumos,wang2024emu3};
        \textbf{\textit{Right:}} \textbf{Which is which?} Among these videos, some were generated with baseline URSA (100 NFEs each, 50 sampling steps with two classifier-free guidance branches), the others with our DDMD-V (1 NFE each). Can you identify which is which? Each prompt has one teacher video and one student video, shown at frames 0, 24, and 48 with matched prompts and seeds. The answers and complete prompts are in footnote$^{\ref{fn:teaser}}$. 
    }
    \label{fig:teaser}
\end{figure}

\begin{abstract}

Discrete diffusion has emerged as a competitive paradigm for visual generation, yet high-quality generation still relies on repeated refinement steps, limiting its use in low-latency interactive video generation.
Compressing this process into a single forward pass is particularly challenging for video, where tens of thousands of categorical variables must jointly establish coherent spatial structure and temporal dynamics without subsequent correction.
In this work, we present \textbf{DDMD-V}, to our knowledge the first one-step distillation framework for uniform discrete diffusion video generation.
DDMD-V extends on-policy distribution matching to the uniform discrete diffusion setting, using student-induced intermediate states along the teacher's metric-dependent corruption path. 
To complement token-level distribution matching, we further introduce spatiotemporal adversarial regularization in the FSQ embedding space, providing a learned signal over multi-token spatial and temporal configurations.
Distilled from URSA-1.7B, our student \textbf{Mei} generates a 49-frame \(320\times512\) video comprising $33{,}280$ discrete tokens in a single network forward pass.
It achieves a VBench Total of 82.25 compared with 81.75 for the 50-step teacher, while reducing the number of function evaluations (NFEs) from 100 to one when counting the teacher's conditional and unconditional guidance branches. 
With BF16 inference, Mei reaches a generation throughput of more than 50 video frames per second on a single H200 GPU.
These results demonstrate that a strong discrete video diffusion model can be distilled into a one-step generator with comparable performance, providing a promising path toward low-latency generative video models. 
The code is released at \url{https://github.com/viiika/DDMD-V}.

\end{abstract}

\section{Introduction}
\label{sec:introduction}

Generating videos with a discrete diffusion model usually requires repeated sampling steps over the same spatiotemporal representation. 
Common discrete corruption processes include absorbing-state masking and uniform token replacement~\citep{austin2021d3pm}.
URSA~\citep{deng2026ursa} achieves high-quality video generation from a uniform categorical source through iterative global refinement along a metric-dependent probability path.
Although each forward pass predicts all tokens in parallel, high-quality generation still relies on multiple refinement steps.
As shown in Fig.~\ref{fig:teaser}, directly reducing URSA's sampling budget substantially degrades its VBench~\citep{huang2024vbench} score. 
Removing this iterative refinement cost while retaining generation quality is therefore an important objective for low-latency discrete video generation and future interactive world model systems.

One-step distillation provides a way to learn a direct generator from an iterative teacher. 
In continuous diffusion, Distribution Matching Distillation (DMD)~\citep{yin2024dmd} trains one-step image generators by matching the student distribution to a pretrained diffusion teacher, while DMD2~\citep{yin2024dmd2} improves training through more accurate tracking of the evolving student distribution and adversarial supervision. 
One-step video generation has also been explored for continuous diffusion models through adversarial post-training~\citep{lin2025apt}, while recent methods study few-step video distillation through trajectory or transition matching~\citep{nie2026tmd}.
In discrete diffusion, Di[M]O~\citep{zhu2025dimo} and Soft-Di[M]O~\citep{zhu2026softdimo} distill masked image diffusion models~\citep{bai2024meissonic} into one-step generators, and discrete moment matching distillation~\citep{hoogeboom2026dmmd} studies efficient generation for discrete text and image models with both uniform and masked processes. 

However, extending distribution matching to discrete video poses additional challenges. 
Specifically, a target video generator must model the joint distribution of tens of thousands of categorical video tokens, capturing both spatial structure and temporal dependencies in a single forward pass. 
Without iterative refinement, these predictions must establish coherent appearance and motion without subsequent opportunities for correction. 
A token-level distribution-matching signal alone may therefore leave important multi-token spatial and temporal dependencies underconstrained.
To our knowledge, one-step distillation of discrete diffusion models for video generation has not yet been demonstrated. 

In this work, we address this challenge with \textbf{Discrete Distribution Matching Distillation for Video (DDMD-V)}, which distills URSA into a generator that produces an entire video token grid from a uniform categorical source in a single forward pass while keeping similar performance.

First, we introduce on-policy categorical distribution matching for uniform discrete diffusion. 
The student first generates complete videos from its current distribution, and we construct supervision states by applying URSA's native metric-dependent corruption process to these student samples. 
At each corrupted state, a frozen guided teacher and a trainable auxiliary denoiser predict clean-token distributions. 
Their difference provides a distribution-matching update directly to the student's categorical logits, without differentiating through sampled token identities. 
Because the auxiliary must continually track the evolving student distribution, we update it more frequently than the student and sample corruption times from an intermediate region of the teacher path. 
Our ablations show that strong one-step performance depends on sufficient coverage of heavily corrupted states, while extending supervision toward the near-clean endpoint provides little additional benefit.

Second, we introduce spatiotemporal adversarial regularization to provide supervision beyond token-wise categorical predictions. 
A patch discriminator compares local spatiotemporal configurations of student videos against cached multi-step teacher samples in the embedding space of URSA's finite scalar quantization (FSQ) tokenizer. 
Expected FSQ embeddings provide a differentiable interface from the discriminator back to categorical student logits. 
The resulting objective complements categorical distribution matching with a learned signal over multi-token spatial and temporal structure, which is particularly important when an entire video must be generated without iterative correction. 
Our ablations show that removing spatiotemporal adversarial regularization reduces VBench Total by 3.51 points.

Distilled from URSA-1.7B, our student is able to generate 49-frame videos at $320\times512$ resolution in a single forward pass and achieves a VBench Total score of 82.25, compared with 81.75 for the 50-step teacher~\citep{huang2024vbench}.
As shown on the left of Fig.~\ref{fig:teaser}, counting conditional and unconditional guidance branches separately, this reduces the number of function evaluations (NFEs) from 100 to one.
In contrast, directly reducing the teacher to a single sampling step uses two NFEs and produces a score of only 58.56. 
The paired examples on the right compare teacher and student clips using matched prompts and corresponding frame indices\footnote{\label{fn:teaser}Fig.~\ref{fig:teaser}, right: rows A and D are URSA (100 NFE), rows B and C are DDMD-V (1 NFE). Prompts: (A, B) ``A cinematic close-up portrait of a smiling woman with curly dark hair, her entire face visible, turning her head gently toward the camera in a sunlit garden, soft background bokeh.'' (C, D) ``A sleek spacecraft flies past a vast ringed planet, illuminated clouds and distant stars in the background, cinematic tracking shot.''}.
These results demonstrate that a strong multi-step uniform discrete video diffusion model can be distilled into a one-step video generator with comparable performance. The main contributions of this work are:
\begin{itemize}
    \item We introduce DDMD-V, to our knowledge the first one-step distillation framework for uniform discrete diffusion video generation, producing an entire video token grid in a single forward pass with comparable performance on visual quality.
    \item We develop an on-policy categorical distribution matching objective together with spatiotemporal adversarial regularization in FSQ embedding space, providing complementary token-level and multi-token supervision for one-step video generation.
    \item Our distillation results on URSA obtain 82.25 VBench versus 81.75 for the 50-step teacher with a $100\times$ reduction in number of function evaluations (NFEs), demonstrating the feasibility of our proposed one-step distillation for uniform discrete video diffusion models.
\end{itemize}

\section{Related Work}
\label{sec:related}

\paragraph{Discrete visual generation.}
Discrete visual models~\citep{austin2021d3pm,gat2024dfm} represent images and videos as categorical tokens and generate them through autoregressive prediction or iterative refinement.
Masked generative transformers enable parallel token prediction for images~\citep{chang2022maskgit,chang2023muse,bai2024meissonic,bai2025masks,li2026nvidia} and videos~\citep{yu2023magvit}, while token-based autoregressive models such as VideoPoet and Emu3 extend next-token prediction to multimodal visual generation~\citep{kondratyuk2023videopoet,wang2024emu3,shi2025muddit}.
Coarse-to-fine autoregressive modeling further reduces sequential decoding: VAR introduces next-scale generation~\citep{tian2024var}, followed by Infinity~\citep{han2025infinity,liu2026infinitystar} and GRN~\citep{han2026grn}.
Recently, URSA~\citep{deng2026ursa} applies a metric-dependent path~\citep{shaul2025kinetic} to uniform discrete video diffusion, and we study whether this iterative refinement can be compressed into a single forward pass.

\paragraph{Distillation of discrete diffusion models.}
Distribution Matching Distillation (DMD)~\citep{yin2024dmd} trains one-step continuous generators by matching their generated distribution to a pretrained diffusion model, while DMD2~\citep{yin2024dmd2} improves tracking of the evolving student distribution and incorporates adversarial supervision.
Recent work extends fast generation to discrete models.
Di4C~\citep{hayakawa2025di4c} models correlations between output dimensions for few-step discrete diffusion.
Di[M]O~\citep{zhu2025dimo} adapts on-policy distribution matching to masked discrete diffusion using corrupted student samples and an auxiliary denoiser, while Soft-Di[M]O~\citep{zhu2026softdimo} introduces differentiable expected token embeddings for adversarial and reward-based refinement.
Other formulations include discrete moment matching beyond individual token predictions~\citep{hoogeboom2026dmmd}.
These methods establish one- and few-step discrete generation primarily for images.
We instead consider uniform discrete diffusion for video. 

\paragraph{Few-step and one-step video generation.}
Recent work has substantially reduced the sampling cost of continuous video diffusion and flow models.
DOLLAR and TMD explore reward-augmented distillation and transition matching for few-step generation~\citep{ding2025dollar,nie2026tmd}.
For causal video models, Self Forcing and related methods reduce the train-inference mismatch through student-generated rollouts and improved few-step training schemes \citep{huang2025selfforcing,zhu2026causalforcing,zheng2026causalrcm}.
At the one-step limit, APT~\citep{lin2025apt} and related methods~\citep{yang2026asd, cheng2026vpae} demonstrate the effectiveness of adversarial supervision for continuous video generation.
More recent methods such as AAD-1~\citep{li2026aad1} and One-Forcing~\citep{feng2026oneforcing} combine distribution-matching or distillation objectives with video-level adversarial signals to address motion collapse and temporal inconsistency.
Our setting differs in representation: we combine on-policy categorical distribution matching with a differentiable adversarial objective in FSQ space, enabling both token-level teacher transfer and learned supervision over multi-token spatiotemporal structure.

\section{Method} 
\label{sec:method}

\subsection{Preliminaries}
\label{sec:preliminaries}

Most diffusion-based visual generators~\citep{sd1,sdxl,flux,sd3} operate in continuous latent spaces, where Gaussian noise is progressively transformed into images or videos through iterative denoising.
An alternative line of work performs diffusion over discrete visual tokens~\citep{chang2022maskgit,chang2023muse,bai2024meissonic,li2026nvidia,deng2026ursa}, enabling generation in the same categorical representation space used by token-based generative models.
Depending on how clean tokens are corrupted toward the noise endpoint, discrete diffusion models commonly adopt either an \emph{absorbing kernel} or a \emph{uniform kernel}. 


\paragraph{Absorbing kernel.}
Let the vocabulary contain $K$ data tokens and an additional absorbing mask token $\mathrm{M}$.
For a clean token $i\in[K]$,
\begin{equation}
q_t^{\mathrm{abs}}(j\mid i)
=
\alpha_t\mathbf{1}[j=i]
+
(1-\alpha_t)\mathbf{1}[j=\mathrm{M}],
\qquad
\alpha_0=0,\;\alpha_1=1.
\end{equation}
Equivalently, its transition matrix is
\begin{equation}
Q_t^{\mathrm{abs}}
=
\begin{bmatrix}
\alpha_t I_K & (1-\alpha_t)\mathbf{1}_K\\
\mathbf{0}_K^\top & 1
\end{bmatrix}.
\end{equation}
At $t=0$, every data token maps deterministically to the mask state.
Masked visual generators such as Meissonic~\citep{bai2024meissonic} and one-step distillation methods such as Di[M]O and
Soft-Di[M]O~\citep{zhu2025dimo,zhu2026softdimo} operate in this source setting.

\paragraph{Uniform kernel.}
Uniform diffusion~\citep{austin2021d3pm,diffusiongemma} instead corrupts clean tokens toward the uniform categorical distribution over the vocabulary:

\begin{equation}
q_t^{\mathrm{uni}}(j\mid i)
=
\alpha_t\mathbf{1}[j=i]
+
\frac{1-\alpha_t}{K},
\end{equation}
or, in matrix form,
\begin{equation}
Q_t^{\mathrm{uni}}
=
\alpha_t I_K
+
(1-\alpha_t)\frac{1}{K}\mathbf{1}\mathbf{1}^\top.
\end{equation}
Its source distribution at $t=0$ is therefore
\begin{equation}
x_0^n \sim \mathrm{Unif}([K])
\end{equation}
independently at each token position.
URSA~\citep{deng2026ursa} preserves this uniform categorical source while using a metric-dependent transition path over the visual codebook.

\begin{figure}[t]
\centering
\resizebox{\textwidth}{!}{
\begin{Overpic}{\includegraphics[width=1.6667\textwidth]{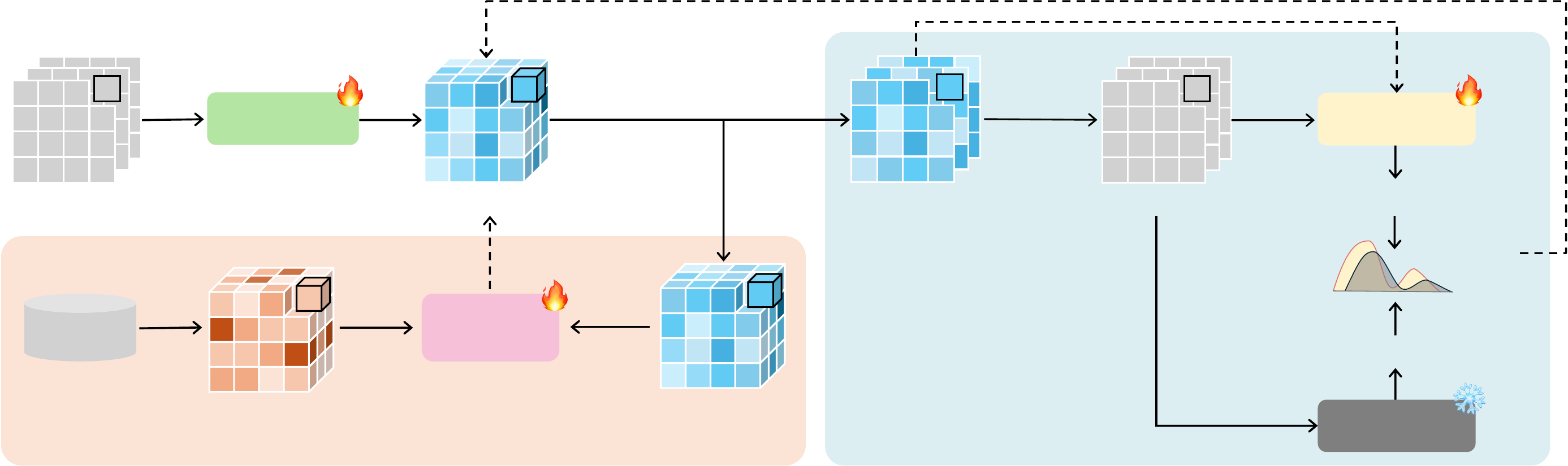}}
\normalsize

\put(0.9,16.5){\makebox[0pt][l]{$\xi\sim\mathrm{Unif}([K])^N$}}
\put(18.0,21.65){\makebox[0pt]{\textbf{Student $\bm{\theta}$}}}
\put(30.45,16.45){\makebox[0pt]{Logits $z_\theta$}}
\put(44.3,23.05){\makebox[0pt]{$\pi_\theta=\mathrm{softmax}(z_\theta(\xi,c))$}}
\put(32.2,27.2){\makebox[0pt][l]{$\widehat{\mathcal{L}}_{\mathrm{DM}}$}}

\put(5.09,8.2){\makebox(0,0){\begin{tabular}{@{}c@{}}
\textbf{Teacher}\\
\textbf{Cache}
\end{tabular}}}

\put(16.9,3.35){\makebox[0pt]{$h^r_n=E_{y_n}$}}

\put(30.9,8.87){\makebox(0,0){\begin{tabular}{@{}c@{}}
\textbf{3D Patch}\\
\textbf{Critic $\bm{\psi}$}
\end{tabular}}}

\put(44.8,3.5){\makebox[0pt]{$h^f_n=\sum_k\pi_{\theta,n}(k)E_k$}}

\put(30.5,12.9){\makebox[0pt][r]{\textit{backprop.}}}
\put(31.9,12.9){\makebox[0pt][l]{$\mathcal{L}_{\mathrm{adv}}$}}

\put(0.9,0.9){\makebox[0pt][l]{\textbf{Spatiotemporal Adversarial Supervision}}}

\put(57.5,16.5){\makebox[0pt]{$\hat{x}\sim\mathrm{Cat}(\pi_\theta)$}}

\put(66.4,22.9){\makebox[0pt]{re-corrupt}}
\put(66.4,20.5){\makebox[0pt]{with $q_t$}}

\put(73.5,16.5){\makebox[0pt]{$x_t\sim q_t(\cdot\mid\hat{x})$}}

\put(88.3,24.6){\makebox[0pt][r]{$\mathcal{L}_A$}}
\put(99.6,28.5){\makebox[0pt][r]{\textit{stop-gradient} $g$}}

\put(88.8,21.6){\makebox[0pt]{\textbf{Auxiliary $\bm{\phi}$}}}
\put(89.0,16.4){\makebox[0pt]{$a_\phi(\cdot\mid x_t,t,c)$}}

\put(89.8,14.0){\makebox[0pt][l]{\textit{KL direction} $g$}}
\put(89.0,6.85){\makebox[0pt]{$b_T(\cdot\mid x_t,t,c)$}}

\put(88.8,2.05){\makebox[0pt]{\textcolor{white}{\textbf{Teacher $T$}}}}

\put(53.2,0.9){\makebox[0pt][l]{\textbf{On-policy Categorical Distribution Matching}}}
\end{Overpic}}

\caption{
\textbf{Overview of DDMD-V.}
The one-step student maps a uniform categorical source $\xi\sim\mathrm{Unif}([K])^N$ to logits $z_\theta$.
The two training branches share the one-step student but use independent minibatches.
\textbf{(A)}: For \emph{on-policy categorical distribution matching} (right), we sample student tokens $\hat{x}$ from $\pi_\theta=\mathrm{softmax}(z_\theta)$ and re-corrupt them along the teacher's native probability path to obtain $x_t$.
A frozen teacher and a trainable auxiliary denoiser predict clean-token distributions from the same corrupted state.
The auxiliary is trained to reconstruct $\hat{x}$, while the detached teacher-auxiliary KL direction $g$ defines the surrogate student update $\widehat{\mathcal L}_{\mathrm{DM}}$ on the original logits.
\textbf{(B)}: For \emph{spatiotemporal adversarial supervision} (left), student probabilities form differentiable expected FSQ fields $h^f_n=\sum_k\pi_{\theta,n}(k)E_k$, which are compared with cached teacher fields $h^r_n=E_{y_n}$ ($E$ is the FSQ embedding matrix) 
using a 3D patch critic $D_\psi$. The adversarial loss backpropagates through the expected-FSQ field to the student.
}
\label{fig:method}
\end{figure}

In this work, we focus on one-step distillation of uniform discrete diffusion for video generation. 
Fig.~\ref{fig:method} summarizes our method.

\subsection{One-Step Discrete Video Generator}
\label{sec:one_step_generator}

Let $N$ denote the number of tokens in a complete video representation, $K$ the vocabulary size, and $c$ the text condition. We draw a source grid
$
    \xi \sim \operatorname{Unif}([K])^N,
$
and let the one-step student $G_\theta$ predict logits
$z_\theta(\xi,c)\in\mathbb{R}^{N\times K}$.
For each position $n$,
\begin{equation}
    \pi_{\theta,n}
    =
    \operatorname{softmax}(z_{\theta,n}),
    \qquad
    \hat{x}_n
    \sim
    \operatorname{Cat}(\pi_{\theta,n}).
\label{eq:student_output}
\end{equation}

Although the final token draws are conditionally factorized, their
distributions are jointly determined by the shared source grid $\xi$, the conditioning $c$, and the full-context computation of $G_\theta$. 
Marginalizing the source therefore defines the distribution induced by $G_\theta$:
\begin{equation}
p_\theta(x\mid c)
=
\mathbb{E}_{\xi}
\left[
    \prod_{n=1}^{N}
    \pi_{\theta,n}(x_n\mid\xi,c)
\right].
\label{eq:student_distribution}
\end{equation}
At inference time, this single network evaluation followed by categorical sampling and decoding constitutes the complete generation process.

DDMD-V trains this generator with two complementary signals.
First, on-policy categorical distribution matching transfers the teacher's denoising predictions around states induced by the current student.
Second, a differentiable spatiotemporal adversarial objective provides field-level supervision over multi-token video structure.

\subsection{On-Policy Categorical Distribution Matching}
\label{sec:distribution_matching}

The one-step student does not visit the intermediate states traversed by the iterative teacher. 
We therefore construct supervision states from samples generated by the current student itself. 

\paragraph{Student-induced intermediate states.}
We first sample a complete student video grid $\hat{x}\sim p_\theta(\cdot\mid c)$.
We then sample a corruption time $t$ from an intermediate interval of the teacher path and re-corrupt the generated video using the teacher's native forward process:
\begin{equation}
    x_t \sim q_t(\cdot\mid\hat{x}).
    \label{eq:on_policy_state}
\end{equation}

\paragraph{Tracking the student distribution.}
A frozen teacher and a trainable auxiliary denoiser are evaluated at the same corrupted state:
\begin{equation}
    b_n
    =
    p_{T,n}(\cdot\mid x_t,t,c),
    \qquad
    a_n
    =
    p_{A,n}^{\phi}(\cdot\mid x_t,t,c).
\label{eq:teacher_aux}
\end{equation}
For timestep-free architectures, the explicit dependence on $t$ is simply
omitted.

The auxiliary denoiser is trained to reconstruct the sampled student video:
\begin{equation}
\mathcal{L}_{A}(\phi)
=
\mathbb{E}
\left[
-\frac{1}{N}
\sum_{n=1}^{N}
\log
p_{A,n}^{\phi}
(\hat{x}_n\mid x_t,t,c)
\right].
\label{eq:auxiliary_objective}
\end{equation}
It therefore tracks the corrupted distribution induced by the current generator, while the frozen teacher provides the target denoising field.
Since the student distribution evolves throughout training, we update the auxiliary more frequently than the student. 

\paragraph{Categorical distribution-matching direction.}
We compare teacher and auxiliary predictions with a weighted bidirectional KL:
\begin{equation}
\mathcal{D}_{\eta}(a,b)
=
(1-\eta)D_{\mathrm{KL}}(b\Vert a)
+
\eta D_{\mathrm{KL}}(a\Vert b).
\label{eq:conditional_divergence}
\end{equation}
Let $\ell_A$ denote the auxiliary logits and define
$r_n=\log a_n-\log b_n$.
The derivative with respect to the auxiliary logits has the closed form
\begin{equation}
g_n
=
(1-\eta)(a_n-b_n)
+
\eta\,
a_n\odot
\left(
    r_n
    -
    \langle a_n,r_n\rangle\mathbf{1}
\right).
\label{eq:categorical_direction}
\end{equation}

Categorical sampling and corruption are non-differentiable.
We therefore detach $g_n$ and transfer this conditional-divergence direction to the student logits at the corresponding original source:
\begin{equation}
\widehat{\mathcal{L}}_{\mathrm{DM}}(\theta)
=
\frac{1}{BN}
\sum_{b=1}^{B}
\sum_{n=1}^{N}
\left\langle
z_{\theta,n}(\xi_b,c_b),
\operatorname{sg}(g_{b,n})
\right\rangle,
\label{eq:dm_surrogate}
\end{equation}
where $B$ is the minibatch size and $\operatorname{sg}$ denotes stop-gradient.
App.~\ref{app:dm-gradient-derivation} gives the derivation.

\subsection{Spatiotemporal Adversarial Supervision}
\label{sec:adversarial}

Distribution matching provides per-position categorical supervision, but a one-step video generator must also form coherent multi-token configurations across space and time without subsequent refinement.
We therefore complement categorical distribution matching with a learned adversarial objective.

\paragraph{Differentiable token-embedding fields.}
Let
$
    E\in\mathbb{R}^{K\times d}
$
denote the embedding table associated with the discrete visual representation with $d$ the embedding dimension.
We maintain a cache of teacher-generated examples
$\mathcal C=\{(c_i,\xi_i,y_i)\}$, where $y_i$ is obtained from the iterative teacher conditioned on $c_i$ and source $\xi_i$.
For adversarial training, the student is evaluated using the same $(c_i,\xi_i)$ and these teacher samples are used as adversarial real examples.

A hard categorical sample does not provide a differentiable interface from a field-level objective to the student logits.
We therefore use the expected token embedding at each position:
\begin{equation}
    h_{\theta,n}^{f}
    =
    \sum_{k=1}^{K}
    \pi_{\theta,n}(k\mid\xi_i,c_i)E_k,
    \qquad
    h_n^{r}
    =
    E_{y_{i,n}}.
\label{eq:expected_embedding}
\end{equation}
After reshaping, $h^f$ and $h^r$ form differentiable student and teacher video fields.
The adversarial gradient can therefore propagate through $h_\theta^f$ to the student's categorical logits; the corresponding Jacobian, including the effect of shared token replacement, is derived in App.~\ref{app:expected-embedding-gradient}.

\paragraph{Shared token replacement.} 
Before discrimination, we apply the same random token replacement to the real and student fields\footnote{Inherited from Soft-Di[M]O~\citep{zhu2026softdimo}. Removing it did not reduce training performance.}.
Let $m_n\in\{0,1\}$ denote a sampled replacement mask and $v_n\sim\operatorname{Unif}([K])$ a replacement token.
For $\omega=(m,v)$, define
\begin{equation}
\mathcal{A}_{\omega}(h)_n
=
(1-m_n)h_n
+
m_nE_{v_n}.
\label{eq:shared_augmentation}
\end{equation}
We use
$\tilde h^f=\mathcal{A}_{\omega}(h^f)$ and
$\tilde h^r=\mathcal{A}_{\omega}(h^r)$ with the same sampled $\omega$.

\paragraph{Spatiotemporal patch discrimination.}
A 3D patch discriminator $D_\psi$ operates on the embedded video fields and produces a grid of local spatiotemporal logits.
Let $\langle\cdot\rangle_{\mathrm{patch}}$ denote averaging over these logits.
We optimize the non-saturating logistic objectives
\begin{equation}
\begin{aligned}
\mathcal{L}_{D}(\psi)
&=
\mathbb{E}
\Big[
\left\langle
\operatorname{softplus}
\left(
D_\psi(\operatorname{sg}(\tilde h^f))
\right)
\right\rangle_{\mathrm{patch}}
+
\left\langle
\operatorname{softplus}
\left(
-D_\psi(\tilde h^r)
\right)
\right\rangle_{\mathrm{patch}}
\Big],
\\
\mathcal{L}_{\mathrm{adv}}(\theta)
&=
\mathbb{E}
\Big[
\left\langle
\operatorname{softplus}
\left(
-D_\psi(\tilde h^f)
\right)
\right\rangle_{\mathrm{patch}}
\Big].
\end{aligned}
\label{eq:adversarial_losses}
\end{equation}

The two objectives provide complementary supervision.
$\widehat{\mathcal{L}}_{\mathrm{DM}}$ transfers the teacher's categorical denoising field around student-generated states, while $\mathcal{L}_{\mathrm{adv}}$ directly evaluates multi-token spatial and
temporal configurations in the generated video field.

\subsection{Overall Objective and Inference}
\label{sec:overall_objective}

The overall student objective is
\begin{equation}
\mathcal{L}_{S}
=
\widehat{\mathcal{L}}_{\mathrm{DM}}
+
\lambda_{\mathrm{adv}}
\mathcal{L}_{\mathrm{adv}}
.
\label{eq:overall_objective}
\end{equation}
Algorithm~\ref{alg:ddmdv} summarizes the core DDMD-V training stage.
At inference time, only the one-step student is retained.
Given a text condition $c$ and an independent uniform categorical source $\xi$, the student predicts all $N$ output-token distributions in a single forward pass.
The resulting categorical grid is sampled once and decoded by the tokenizer decoder. 

\begin{algorithm}[t]
\caption{\textbf{DDMD-V training.}}
\label{alg:ddmdv}
\small
\begin{algorithmic}[1]

\Require frozen teacher $p_T$; student $G_\theta$; auxiliary denoiser
$p_A^\phi$; critic $D_\psi$; prompt distribution $\mathcal D$;
teacher cache $\mathcal C=\{(c,\xi,y)\}$; embedding table $E$;
corruption process $q_t$; update ratio $R$

\Repeat
    \State Initialize the accumulated student gradient to zero
    \For{$r=1,\ldots,R$}

        \Statex \textit{// On-policy categorical distribution matching}
        \State Sample a minibatch of $B$ prompts $c\sim\mathcal D$ and sources
        $\xi\sim\operatorname{Unif}([K])^N$
        \State Sample $\hat{x}\sim\operatorname{Cat}(\operatorname{softmax}(z_\theta(\xi,c)))$,
        a corruption level $t$, and $x_t\sim q_t(\cdot\mid\hat{x})$
        \State Update $\phi$ using $\mathcal L_A$
        \State Compute $b=p_T(\cdot\mid x_t,t,c)$, $a=p_A^\phi(\cdot\mid x_t,t,c)$,
        and $g=\nabla_{\ell_A}\mathcal D_\eta(a,b)$

        \Statex \textit{// Spatiotemporal adversarial supervision}
        \State Independently sample a minibatch $(c',\xi',y)\sim\mathcal C$
        \State Construct $h^f_n=\sum_k\pi_{\theta,n}(k\mid\xi',c')E_k$ and $h^r_n=E_{y_n}$
        \State Apply the same token replacement
        $\tilde h^f=\mathcal A_\omega(h^f)$, $\tilde h^r=\mathcal A_\omega(h^r)$
        \State Update $\psi$ using $\mathcal L_D(\tilde h^f,\tilde h^r)$, then compute
        $\mathcal L_{\mathrm{adv}}$ with the updated critic

        \Statex \textit{// Accumulate student update}
        \State Recompute $z_\theta(\xi,c)$ and form
        $\widehat{\mathcal L}_{\mathrm{DM}}=\frac{1}{BN}\sum_{(\xi,c)}\sum_{n=1}^{N}
        \langle z_{\theta,n}(\xi,c),\operatorname{sg}(g_n)\rangle$
        \State Add $\frac{1}{R}\nabla_\theta\big(\widehat{\mathcal L}_{\mathrm{DM}}
        +\lambda_{\mathrm{adv}}\mathcal L_{\mathrm{adv}}\big)$ to the accumulated gradient

    \EndFor
    \State Update $\theta$ once using the accumulated gradient
\Until{convergence}

\State \Return one-step generator $G_\theta$

\end{algorithmic}
\end{algorithm}

\begin{figure}[t]
\centering
\includegraphics[width=1.0\textwidth]{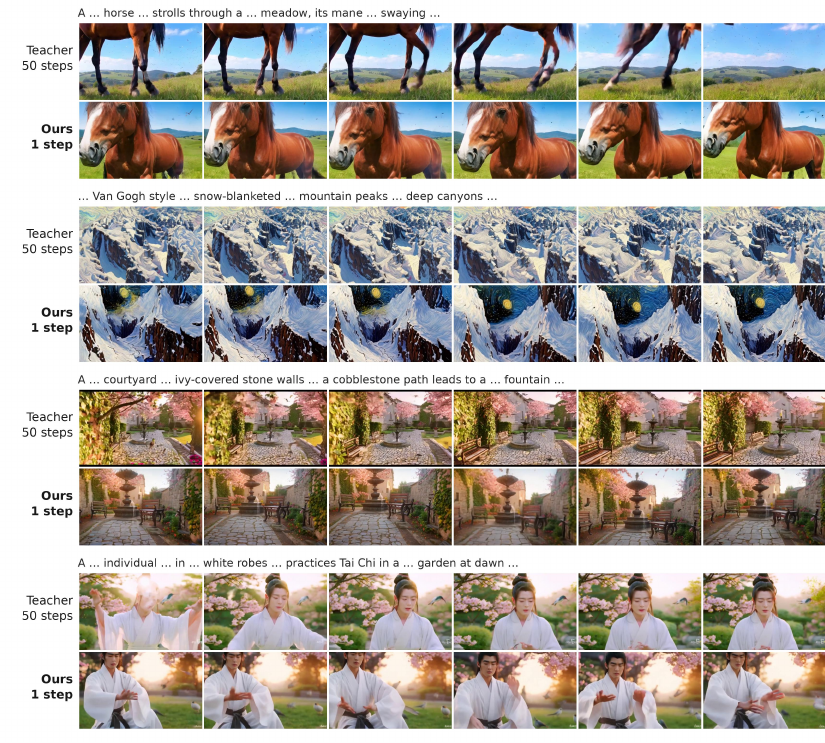}
\caption{
Each pair shows frames $0,10,19,29,38,48$ from a 49-frame $320\!\times\!512$ video generated from the same prompt and seed.
The 50-step URSA-1.7B teacher with CFG $7.0$ (100 NFEs) is shown above, and our one-step student (1 NFE, without a separate CFG branch) below.
The examples highlight differences in framing, appearance preservation, scene structure, and articulated motion.
For readability, prompts are shortened to content words.
}
\label{fig:qual-main}
\end{figure}

\section{Experiments}
\label{sec:experiments}

\subsection{Experimental Setup}
\label{sec:exp-setup}

\paragraph{Teacher and representation.}
We instantiate DDMD-V with URSA-1.7B~\citep{deng2026ursa}.
Both teacher and student generate 49-frame videos at $320\times512$ resolution.
URSA represents each video using a finite scalar quantization (FSQ) tokenizer~\citep{mentzer2024fsq}, producing a $13\times40\times64$ latent grid ($N=33{,}280$ categorical variables) with a vocabulary of $K=64{,}000$ tokens.
The teacher uses 50 sampling steps with classifier-free guidance (CFG) scale $7$, while the distilled student generates the complete token grid in one forward pass without an additional guidance branch.
Counting the teacher's conditional and unconditional branches separately, this corresponds to 100 teacher NFEs versus one student NFE.

\paragraph{Training.}
Following URSA, training prompts are sampled from Koala-36M~\citep{wang2025koala36m}. 
For distribution matching, we sample corruption times as
$ t \sim \mathcal{U}(0.05,0.65) $
and re-corrupt student-generated videos using URSA's native metric-dependent probability path.
We use the balanced bidirectional-KL direction with $\eta=0.5$.
For adversarial supervision, we use a cache of 9,600 videos generated by the 50-step teacher and the differentiable expected-FSQ representation described in Sec.~\ref{sec:adversarial}.
The complete training schedule, optimization details, and critic architecture are provided in App.~\ref{app:exp-setup}.

\paragraph{Evaluation protocols.}
Our primary evaluation uses the 16-dimension VBench~\citep{huang2024vbench} metrics following URSA~\citep{deng2026ursa} evaluation settings.
For each evaluated model, we generate five videos for each of 946 prompts, yielding 4,730 videos at 49 frames and $320\times512$ resolution. 
Teacher and student generations use VBench's corresponding dense rewritten captions.
We additionally sample 1,000 prompts from Koala-36M for VideoReward~\citep{liu2026videoreward} and pairwise preference comparisons between DDMD-V and URSA at 8, 16, and 50 sampling steps.
Full evaluation protocols are provided in App.~\ref{app:pref-protocol}.

\begin{table}[t]
\centering
\caption{Text-to-video evaluation on VBench. Lumos-1~\citep{yuan2025lumos}, Emu3~\citep{wang2024emu3}, and OmniGen-AR~\citep{wang2026omnigen} are reported by their authors. The others are evaluated under the same 16-dimension VBench evaluation settings. \textbf{Bold} indicates the best value within the URSA/DDMD-V comparison block. \textit{Subject}, \textit{Action} and \textit{Object} denote Subject Consistency, Human Action and Object Class. Scores for all 16 dimensions are reported in App.~\ref{app:vbench_full} (Tab.~\ref{tab:vbench_full}).}
\label{tab:main}
\small
\setlength{\tabcolsep}{2.0pt}
\begin{adjustbox}{max width=\linewidth}
\begin{tabular}{lrrrrrrrrrrrr}
\toprule
Model & Params & Steps & NFE & Total & Quality & Semantic & Subject & Action & Object & Color & Aesthetic & Imaging \\
\midrule
\multicolumn{13}{l}{\textit{Discrete / autoregressive video models (as reported)}} \\
Lumos-1 & 3.6B & -- & -- & 78.3 & 79.5 & 73.5 & 95.5 & -- & 90.1 & 82.0 & -- & 58.0 \\
Emu3 & 8B & -- & -- & 81.0 & 84.1 & 68.4 & 95.3 & 77.7 & 86.2 & 88.3 & 59.6 & 62.6 \\
OmniGen-AR & 0.5B & -- & -- & 74.72 & 76.60 & 67.20 & -- & -- & -- & -- & -- & -- \\
OmniGen-AR & 1.5B & -- & -- & 80.02 & 81.51 & 78.08 & -- & -- & -- & -- & -- & -- \\
\midrule
\multicolumn{13}{l}{\textit{URSA sampling sweep under our protocol}} \\
URSA & 1.7B & 1 & 2 & 58.56 & 67.05 & 24.56 & 89.99 & 3.00 & 12.42 & 75.08 & 29.99 & 29.50 \\
URSA & 1.7B & 4 & 8 & 61.52 & 69.15 & 31.04 & 86.29 & 23.60 & 24.51 & 64.08 & 37.12 & 42.63 \\
URSA & 1.7B & 8 & 16 & 75.55 & 78.17 & 65.10 & 91.40 & 86.60 & 80.49 & 72.94 & 54.65 & 52.13 \\
URSA & 1.7B & 16 & 32 & 80.83 & 82.25 & 75.17 & 95.00 & 94.40 & 92.23 & 77.22 & 61.09 & 58.80 \\
URSA & 1.7B & 32 & 64 & 81.70 & 82.89 & \textbf{76.94} & 95.69 & 95.60 & \textbf{93.80} & 79.85 & 61.95 & 61.12 \\
URSA & 1.7B & 50 & 100 & 81.75 & 82.96 & 76.88 & 95.79 & 93.60 & 92.66 & 79.80 & \textbf{62.10} & \textbf{62.23} \\
\midrule
Ours & 1.7B & 1 & 1 & \textbf{82.25} & \textbf{83.68} & 76.56 & \textbf{96.39} & \textbf{97.80} & 92.26 & \textbf{83.45} & 60.93 & 60.19 \\
\bottomrule
\end{tabular}
\end{adjustbox}
\end{table}

\subsection{Quantitative Comparisons}
\label{sec:main_results}

Table~\ref{tab:main} compares DDMD-V with its teacher on VBench.
Simply truncating the iterative sampler of URSA is ineffective: the teacher scores 58.56 with one sampling step and 61.52 with four steps.
Its performance becomes competitive only after substantially more iterative refinement, reaching 81.75 at 50 steps.
In contrast, DDMD-V generates videos in one forward pass and obtains a VBench Total of 82.25. 
Complementary VideoReward results show the same trend and are reported in App.~\ref{app:videoreward}.

\paragraph{Wall-clock acceleration.}
The NFE reduction translates into substantial measured acceleration.
On a single H200 in bfloat16 at batch size one, generating a 49-frame $320\times512$ clip end to end, including text encoding and VAE decoding, takes 72.26 seconds for the 50-step teacher and 0.93 seconds for the one-step student, a $77.7\times$ reduction in wall-clock latency.

\subsection{Qualitative Comparisons}

We compare paired generations from the 50-step teacher and DDMD-V using matched prompts and seeds.
Fig.~\ref{fig:qual-main} shows representative examples spanning subject consistency, appearance, scene structure, and articulated motion.
Despite using a single forward pass, the student can preserve global structure throughout the clip: it maintains the full horse within the frame, retains the requested painterly appearance, preserves scene elements such as the fountain and cobblestone path, and produces a clearer sequence of distinct Tai Chi poses.

To distinguish distillation from simply truncating the teacher sampler, App.~\ref{app:qual-eval} visualizes the same teacher at progressively smaller sampling budgets.

\begin{figure}[t]
\centering
\includegraphics[width=0.9\textwidth]{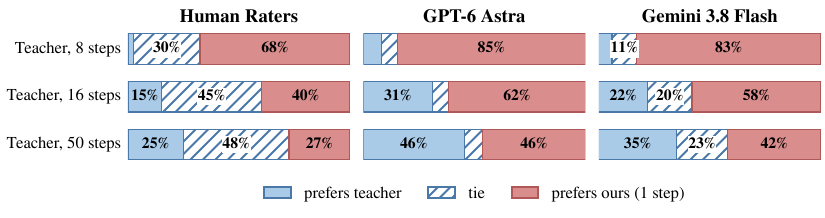}
\caption{
Pairwise preference against the multi-step teacher.
}
\label{fig:preference}
\end{figure}

\paragraph{Human and model-based evaluation.}
We evaluate pairwise preferences using human raters, GPT-6 Astra, and Gemini~3.8~Flash, with each comparison labeled as preferring the teacher, preferring our model, or a tie.
As shown in Fig.~\ref{fig:preference}, all three judges strongly prefer our one-step student to the 8-step teacher.
The gap narrows with additional teacher sampling, and the student approaches preference parity with the full 50-step teacher.

\subsection{Ablations}
\label{sec:ablations}

We ablate the core design choices of DDMD-V.
Within each ablation block, variants differ only in the stated factor. 
Note these checkpoints are intended for ablations and do not correspond to the final model trained with the complete schedule.
Tab.~\ref{tab:main_ablations} reports the primary comparisons and broader sensitivity analyses are provided in App.~\ref{app:ablations}.

\begin{table}[t]
\centering
\small

\begin{minipage}[t]{0.31\linewidth}
\centering
\textbf{(a) Spatiotemporal critic}\\[2pt]
\begin{tabular}{lr}
\toprule
Variant & VBench \\
\midrule
No critic            & 78.17 \\
Temporal kernel $1$  & 78.78 \\
\textbf{Full critic} & \textbf{81.68} \\
\bottomrule
\end{tabular}
\end{minipage}
\hfill
\begin{minipage}[t]{0.24\linewidth}
\centering
\textbf{(b) Corruption range}\\[2pt]
\begin{tabular}{cc}
\toprule
$t_{\max}$ & VBench \\
\midrule
\textbf{0.65} & \textbf{81.68} \\
0.80 & 81.54 \\
0.90 & 81.33 \\
\bottomrule
\end{tabular}
\end{minipage}
\hfill
\begin{minipage}[t]{0.38\linewidth}
\centering
\textbf{(c) Corruption coverage}\\[2pt]
\begin{tabular}{lr}
\toprule
Sampling & VBench \\
\midrule
Uniform $t\in[0.05,0.65]$  & \textbf{81.68} \\
Entropy $+$ 30\% source & 81.45 \\
Entropy only            & 74.63 \\
\bottomrule
\end{tabular}
\end{minipage}

\caption{
Ablations.
Values are VBench after the same training updates.
(a) removes adversarial supervision or its temporal convolutional extent.
(b) varies the upper bound of uniform corruption-time sampling.
(c) changes the sampling distribution: the entropy band is $t\in[0.688,0.970]$, while ``30\% source'' assigns 30\% samples to the more heavily corrupted region $t<0.688$.
}
\label{tab:main_ablations}
\end{table}

\paragraph{Spatiotemporal adversarial supervision.}
Removing the critic reduces VBench by $3.51$ points, while restricting its temporal kernel to 1 costs $2.90$ points.
Per-dimension analysis shows that both ablations substantially degrade subject consistency, background consistency, and temporal flickering. 
Detailed per-dimension results are reported in App.~\ref{app:critic-diagnostics}.
Thus, token-level distribution matching alone is insufficient for preserving multi-token video structure in the one-step regime.

\paragraph{Corruption-time coverage.}
The one-step student benefits primarily from coverage of heavily corrupted, source-near states.
Extending the uniform range from $t_{\max}=0.65$ to $0.90$ slightly lowers VBench.
Conversely, moving all training states into the entropy-defined band reduces VBench Total to 74.63.
Drawing only 30\% of samples from the heavily corrupted region $t<0.688$ recovers 6.82 points, bringing it close to our default.
Thus, sufficient coverage of heavily corrupted states is essential, whereas supervision on lightly corrupted states brings little additional benefit.

\section{Conclusion}
\label{sec:conclusion}

We presented \textbf{DDMD-V}, a one-step distillation framework for uniform discrete diffusion video generation.
DDMD-V combines on-policy categorical distribution matching along the teacher's native corruption path with spatiotemporal adversarial regularization, enabling a student to generate an entire discrete video token grid in a single forward pass.
Distilled from URSA-1.7B, our one-step model achieves comparable performance with the 50-step teacher while reducing the number of function evaluations from 100 to one.
This reduction translates to a measured $77.7\times$ wall-clock speedup.
As a result, DDMD-V demonstrates that a strong uniform discrete video diffusion model can be effectively distilled into a direct generator, opening a path toward substantially lower-latency discrete video generation.

\paragraph{Limitations.}
Although DDMD-V is on par with the 50-step teacher in VBench Total, we do not regard VBench as a perfect measure of video quality.
Its dimensions score per-frame quality, consistency and prompt alignment, but they do not fully reflect the stability of motion or the logic of character actions over time.
Qualitatively, our student still falls short of the teacher on these aspects, which we expect to partially address in future work.
In addition, the discrete diffusion paradigm~\citep{bai2025masks} still lacks strong and widely adopted video foundation models.

\clearpage


\bibliography{iclr2027_conference}

@inproceedings{huang2024vbench,
  title={{VBench}: Comprehensive benchmark suite for video generative models},
  author={Huang, Ziqi and He, Yinan and Yu, Jiashuo and Zhang, Fan and Si, Chenyang and Jiang, Yuming and Zhang, Yuanhan and Wu, Tianxing and Jin, Qingyang and Chanpaisit, Nattapol and others},
  booktitle={2024 IEEE/CVF Conference on Computer Vision and Pattern Recognition (CVPR)},
  pages={21807--21818},
  year={2024},
  organization={IEEE}
}

@article{bai2025masks,
  title={From Masks to Worlds: A Hitchhiker's Guide to World Models},
  author={Bai, Jinbin and Lei, Yu and Wu, Hecong and Zhu, Yuchen and Li, Shufan and Xin, Yi and Li, Xiangtai and Tao, Molei and Grover, Aditya and Yang, Ming-Hsuan},
  journal={arXiv preprint arXiv:2510.20668},
  year={2025}
}

@article{shi2025muddit,
  title={Muddit: Liberating generation beyond text-to-image with a unified discrete diffusion model},
  author={Shi, Qingyu and Bai, Jinbin and Zhao, Zhuoran and Chai, Wenhao and Yu, Kaidong and Wu, Jianzong and Song, Shuangyong and Tong, Yunhai and Li, Xiangtai and Li, Xuelong and others},
  journal={arXiv preprint arXiv:2505.23606},
  year={2025}
}

@article{yuan2025lumos,
  title={{Lumos-1}: On autoregressive video generation from a unified model perspective},
  author={Yuan, Hangjie and Chen, Weihua and Cen, Jun and Yu, Hu and Liang, Jingyun and Chang, Shuning and Lin, Zhihui and Feng, Tao and Liu, Pengwei and Xing, Jiazheng and others},
  journal={arXiv preprint arXiv:2507.08801},
  year={2025}
}

@article{wang2024emu3,
  title={{Emu3}: Next-token prediction is all you need},
  author={Wang, Xinlong and Zhang, Xiaosong and Luo, Zhengxiong and Sun, Quan and Cui, Yufeng and Wang, Jinsheng and Zhang, Fan and Wang, Yueze and Li, Zhen and Yu, Qiying and others},
  journal={arXiv preprint arXiv:2409.18869},
  year={2024}
}

@inproceedings{deng2026ursa,
  title={Uniform discrete diffusion with metric path for video generation},
  author={Deng, Haoge and Pan, Ting and Zhang, Fan and Liu, Yang and Luo, Zhuoyan and Cui, Yufeng and Wang, Wenxuan and Shen, Chunhua and Shan, Shiguang and Zhang, Zhaoxiang and others},
  booktitle={International Conference on Learning Representations},
  year={2026}
}

@article{austin2021d3pm,
  title={Structured denoising diffusion models in discrete state-spaces},
  author={Austin, Jacob and Johnson, Daniel D and Ho, Jonathan and Tarlow, Daniel and Van Den Berg, Rianne},
  journal={Advances in neural information processing systems},
  volume={34},
  pages={17981--17993},
  year={2021}
}

@inproceedings{yin2024dmd,
  title={One-step diffusion with distribution matching distillation},
  author={Yin, Tianwei and Gharbi, Micha{\"e}l and Zhang, Richard and Shechtman, Eli and Durand, Fredo and Freeman, William T and Park, Taesung},
  booktitle={2024 IEEE/CVF Conference on Computer Vision and Pattern Recognition (CVPR)},
  pages={6613--6623},
  year={2024},
  organization={IEEE}
}

@article{yin2024dmd2,
  title={Improved distribution matching distillation for fast image synthesis},
  author={Yin, Tianwei and Gharbi, Micha{\"e}l and Park, Taesung and Zhang, Richard and Shechtman, Eli and Durand, Fredo and Freeman, William T},
  journal={Advances in neural information processing systems},
  volume={37},
  pages={47455--47487},
  year={2024}
}

@article{lin2025apt,
  title={Diffusion adversarial post-training for one-step video generation},
  author={Lin, Shanchuan and Xia, Xin and Ren, Yuxi and Yang, Ceyuan and Xiao, Xuefeng and Jiang, Lu},
  journal={arXiv preprint arXiv:2501.08316},
  year={2025}
}

@inproceedings{zhu2025dimo,
  title={{Di[M]O}: Distilling masked diffusion models into one-step generator},
  author={Zhu, Yuanzhi and Wang, Xi and Lathuili{\`e}re, St{\'e}phane and Kalogeiton, Vicky},
  booktitle={2025 IEEE/CVF International Conference on Computer Vision (ICCV)},
  pages={18606--18618},
  year={2025},
  organization={IEEE}
}

@inproceedings{zhu2026softdimo,
  title={{Soft-Di[M]O}: Improving one-step discrete image generation with soft embeddings},
  author={Zhu, Yuanzhi and Wang, Xi and Lathuili{\`e}re, St{\'e}phane and Kalogeiton, Vicky},
  booktitle={International Conference on Learning Representations},
  year={2026}
}

@article{hoogeboom2026dmmd,
  title={Beyond single tokens: Distilling discrete diffusion models via discrete {MMD}},
  author={Hoogeboom, Emiel and Ruhe, David and Heek, Jonathan and Mensink, Thomas and Salimans, Tim},
  journal={arXiv preprint arXiv:2603.20155},
  year={2026}
}

@article{nie2026tmd,
  title={Transition matching distillation for fast video generation},
  author={Nie, Weili and Berner, Julius and Ma, Nanye and Liu, Chao and Xie, Saining and Vahdat, Arash},
  journal={arXiv preprint arXiv:2601.09881},
  year={2026}
}

@inproceedings{bai2024meissonic,
  title={Meissonic: Revitalizing masked generative transformers for efficient high-resolution text-to-image synthesis},
  author={Bai, Jinbin and Ye, Tian and Chow, Wei and Song, Enxin and Chen, Qing-Guo and Li, Xiangtai and Dong, Zhen and Zhu, Lei and Yan, Shuicheng},
  booktitle={International Conference on Learning Representations},
  year={2025}
}

@inproceedings{chang2022maskgit,
  title={{MaskGIT}: Masked generative image transformer},
  author={Chang, Huiwen and Zhang, Han and Jiang, Lu and Liu, Ce and Freeman, William T},
  booktitle={2022 IEEE/CVF Conference on Computer Vision and Pattern Recognition (CVPR)},
  pages={11305--11315},
  year={2022},
  organization={IEEE}
}

@article{chang2023muse,
  title={{Muse}: Text-to-image generation via masked generative transformers},
  author={Chang, Huiwen and Zhang, Han and Barber, Jarred and Maschinot, AJ and Lezama, Jose and Jiang, Lu and Yang, Ming-Hsuan and Murphy, Kevin and Freeman, William T and Rubinstein, Michael and others},
  journal={arXiv preprint arXiv:2301.00704},
  year={2023}
}

@article{li2026nvidia,
  title={{Nemotron-Labs-Diffusion-Image}: Advancing Masked Discrete Diffusion for High-Resolution Image Synthesis},
  author={Li, Shufan and Heinrich, Greg and Ye, Hanrong and Fu, Yonggan and Grover, Aditya and Kautz, Jan and Molchanov, Pavlo},
  journal={arXiv preprint arXiv:2606.29814},
  year={2026}
}

@inproceedings{yu2023magvit,
  title={{MAGVIT}: Masked generative video transformer},
  author={Yu, Lijun and Cheng, Yong and Sohn, Kihyuk and Lezama, Jos{\'e} and Zhang, Han and Chang, Huiwen and Hauptmann, Alexander G and Yang, Ming-Hsuan and Hao, Yuan and Essa, Irfan and others},
  booktitle={2023 IEEE/CVF Conference on Computer Vision and Pattern Recognition (CVPR)},
  pages={10459--10469},
  year={2023},
  organization={IEEE}
}

@article{kondratyuk2023videopoet,
  title={{VideoPoet}: A large language model for zero-shot video generation},
  author={Kondratyuk, Dan and Yu, Lijun and Gu, Xiuye and Lezama, Jos{\'e} and Huang, Jonathan and Schindler, Grant and Hornung, Rachel and Birodkar, Vighnesh and Yan, Jimmy and Chiu, Ming-Chang and others},
  journal={arXiv preprint arXiv:2312.14125},
  year={2023}
}

@article{tian2024var,
  title={Visual autoregressive modeling: Scalable image generation via next-scale prediction},
  author={Tian, Keyu and Jiang, Yi and Yuan, Zehuan and Peng, Bingyue and Wang, Liwei},
  journal={Advances in neural information processing systems},
  volume={37},
  pages={84839--84865},
  year={2024}
}

@inproceedings{han2025infinity,
  title={{Infinity}: Scaling bitwise autoregressive modeling for high-resolution image synthesis},
  author={Han, Jian and Liu, Jinlai and Jiang, Yi and Yan, Bin and Zhang, Yuqi and Yuan, Zehuan and Peng, Bingyue and Liu, Xiaobing},
  booktitle={2025 IEEE/CVF Conference on Computer Vision and Pattern Recognition (CVPR)},
  pages={15733--15744},
  year={2025},
  organization={IEEE}
}

@article{liu2026infinitystar,
  title={{InfinityStar}: Unified Spacetime {AutoRegressive} Modeling for Visual Generation},
  author={Liu, Jinlai and Han, Jian and Yan, Bin and Wu, Hui and Zhu, Fengda and Wang, Xing and Jiang, Yi and Peng, Bingyue and Yuan, Zehuan},
  journal={Advances in Neural Information Processing Systems},
  volume={38},
  pages={170054--170072},
  year={2025}
}

@inproceedings{han2026grn,
  title={Generative Refinement Networks for Visual Synthesis},
  author={Han, Jian and Liu, Jinlai and Wang, Jiahuan and Peng, Bingyue and Yuan, Zehuan},
  booktitle={European Conference on Computer Vision},
  pages={566--585},
  year={2026},
  organization={Springer}
}

@inproceedings{shaul2025kinetic,
  title={Flow matching with general discrete paths: A kinetic-optimal perspective},
  author={Shaul, Neta and Gat, Itai and Havasi, Marton and Severo, Daniel and Sriram, Anuroop and Holderrieth, Peter and Karrer, Brian and Lipman, Yaron and Chen, Ricky TQ},
  booktitle={International Conference on Learning Representations},
  year={2025}
}

@article{gat2024dfm,
  title={Discrete flow matching},
  author={Gat, Itai and Remez, Tal and Shaul, Neta and Kreuk, Felix and Chen, Ricky TQ and Synnaeve, Gabriel and Adi, Yossi and Lipman, Yaron},
  journal={Advances in Neural Information Processing Systems},
  volume={37},
  pages={133345--133385},
  year={2024}
}

@article{hayakawa2025di4c,
  title={Distillation of discrete diffusion through dimensional correlations},
  author={Hayakawa, Satoshi and Takida, Yuhta and Imaizumi, Masaaki and Wakaki, Hiromi and Mitsufuji, Yuki},
  journal={arXiv preprint arXiv:2410.08709},
  year={2024}
}

@inproceedings{ding2025dollar,
  title={{DOLLAR}: Few-step video generation via distillation and latent reward optimization},
  author={Ding, Zihan and Jin, Chi and Liu, Difan and Zheng, Haitian and Singh, Krishna Kumar and Zhang, Qiang and Kang, Yan and Lin, Zhe and Liu, Yuchen},
  booktitle={2025 IEEE/CVF International Conference on Computer Vision (ICCV)},
  pages={17961--17971},
  year={2025},
  organization={IEEE}
}

@article{huang2025selfforcing,
  title={{Self Forcing}: Bridging the train-test gap in autoregressive video diffusion},
  author={Huang, Xun and Li, Zhengqi and He, Guande and Zhou, Mingyuan and Shechtman, Eli},
  journal={Advances in Neural Information Processing Systems},
  volume={38},
  pages={167283--167308},
  year={2025}
}

@article{zhu2026causalforcing,
  title={Causal forcing: Autoregressive diffusion distillation done right for high-quality real-time interactive video generation},
  author={Zhu, Hongzhou and Zhao, Min and He, Guande and Su, Hang and Li, Chongxuan and Zhu, Jun},
  journal={arXiv preprint arXiv:2602.02214},
  year={2026}
}

@article{zheng2026causalrcm,
  title={{Causal-rCM}: A Unified Teacher-Forcing and Self-Forcing Open Recipe for Autoregressive Diffusion Distillation in Streaming Video Generation and Interactive World Models},
  author={Zheng, Kaiwen and He, Guande and Zhao, Min and Zhang, Jintao and Chen, Huayu and Chen, Jianfei and Lin, Chen-Hsuan and Liu, Ming-Yu and Zhu, Jun and Ma, Qianli},
  journal={arXiv preprint arXiv:2606.25473},
  year={2026}
}

@article{feng2026oneforcing,
  title={{One-Forcing}: Towards Stable One-Step Autoregressive Video Generation},
  author={Feng, Jiaqi and Cui, Justin and Ban, Yuanhao and Hsieh, Cho-Jui},
  journal={arXiv preprint arXiv:2605.23458},
  year={2026}
}

@article{li2026aad1,
  title={{AAD-1}: Asymmetric Adversarial Distillation for One-Step Autoregressive Video Generation},
  author={Li, Haobo and Zeng, Yanhong and Lu, Yunhong and Zhu, Jiapeng and Ouyang, Hao and Wang, Qiuyu and Cheng, Ka Leong and Shen, Yujun and Zhang, Zhipeng},
  journal={arXiv preprint arXiv:2606.03972},
  year={2026}
}

@inproceedings{yang2026asd,
  title={Towards one-step causal video generation via adversarial self-distillation},
  author={Yang, Yongqi and Huang, Huayang and Peng, Xu and Hu, Xiaobin and Luo, Donghao and Zhang, Jiangning and Wang, Chengjie and Wu, Yu},
  booktitle={International Conference on Learning Representations},
  year={2026}
}

@inproceedings{cheng2026vpae,
  title={Phased one-step adversarial equilibrium for video diffusion models},
  author={Cheng, Jiaxiang and Ma, Bing and Ren, Xuhua and Jin, Hongyi Henry and Yu, Kai and Zhang, Peng and Li, Wenyue and Zhou, Yuan and Zheng, Tianxiang and Lu, Qinglin},
  booktitle={Proceedings of the AAAI Conference on Artificial Intelligence},
  volume={40},
  pages={3237--3245},
  year={2026}
}

@inproceedings{sd1,
  title={High-resolution image synthesis with latent diffusion models},
  author={Rombach, Robin and Blattmann, Andreas and Lorenz, Dominik and Esser, Patrick and Ommer, Bj{\"o}rn},
  booktitle={2022 IEEE/CVF conference on computer vision and pattern recognition (CVPR)},
  pages={10674--10685},
  year={2022},
  organization={IEEE}
}

@inproceedings{sdxl,
  title={{SDXL}: Improving latent diffusion models for high-resolution image synthesis},
  author={Podell, Dustin and English, Zion and Lacey, Kyle and Blattmann, Andreas and Dockhorn, Tim and M{\"u}ller, Jonas and Penna, Joe and Rombach, Robin},
  booktitle={International Conference on Learning Representations},
  year={2024}
}

@article{flux,
  title={{FLUX.1 Kontext}: Flow matching for in-context image generation and editing in latent space},
  author={Labs, Black Forest and Batifol, Stephen and Blattmann, Andreas and Boesel, Frederic and Consul, Saksham and Diagne, Cyril and Dockhorn, Tim and English, Jack and English, Zion and Esser, Patrick and others},
  journal={arXiv preprint arXiv:2506.15742},
  year={2025}
}

@inproceedings{sd3,
  title={Scaling rectified flow transformers for high-resolution image synthesis},
  author={Esser, Patrick and Kulal, Sumith and Blattmann, Andreas and Entezari, Rahim and M{\"u}ller, Jonas and Saini, Harry and Levi, Yam and Lorenz, Dominik and Sauer, Axel and Boesel, Frederic and others},
  booktitle={Forty-first international conference on machine learning},
  year={2024}
}

@article{diffusiongemma,
  title={{DiffusionGemma} Technical Report},
  author={{DiffusionGemma Team} and Ta{\"\i}ga, Adrien Ali and Assiene, James and Calandriello, Daniele and Chaabouni, Rahma and Gante, Jo{\~a}o and von Glehn, Tamara and Keating, Nate and Knutsen, Chris and Kukla, Martin and others},
  journal={arXiv preprint arXiv:2608.00146},
  year={2026}
}

@inproceedings{mentzer2024fsq,
  title={Finite scalar quantization: {VQ-VAE} made simple},
  author={Mentzer, Fabian and Minnen, David and Agustsson, Eirikur and Tschannen, Michael},
  booktitle={International Conference on Learning Representations},
  year={2024}
}

@article{wang2026omnigen,
  title={{OmniGen-AR}: Autoregressive any-to-image generation},
  author={Wang, Junke and Wang, Xun and Guo, Qiushan and Sun, Peize and Huang, Weilin and Wu, Zuxuan and Jiang, Yu-Gang},
  journal={Advances in Neural Information Processing Systems},
  volume={38},
  pages={53050--53071},
  year={2025}
}

@inproceedings{wang2025koala36m,
  title={{Koala-36M}: A large-scale video dataset improving consistency between fine-grained conditions and video content},
  author={Wang, Qiuheng and Shi, Yukai and Ou, Jiarong and Chen, Rui and Lin, Ke and Wang, Jiahao and Jiang, Boyuan and Yang, Haotian and Zheng, Mingwu and Tao, Xin and others},
  booktitle={2025 IEEE/CVF Conference on Computer Vision and Pattern Recognition (CVPR)},
  pages={8428--8437},
  year={2025},
  organization={IEEE}
}

@article{liu2026videoreward,
  title={Improving video generation with human feedback},
  author={Liu, Jie and Liu, Gongye and Liang, Jiajun and Yuan, Ziyang and Liu, Xiaokun and Zheng, Mingwu and Wu, Xiele and Wang, Qiulin and Xia, Menghan and Wang, Xintao and others},
  journal={Advances in Neural Information Processing Systems},
  volume={38},
  pages={82155--82192},
  year={2025}
}
\bibliographystyle{iclr2027_conference}

\clearpage

\appendix

\section{Derivations and Gradient Interfaces}
\label{app:derivations}

We provide the derivations underlying the categorical distribution-matching direction and the differentiable interface between categorical student predictions and the spatiotemporal critic.
All categorical probability vectors below are produced by softmax and therefore have strictly positive entries.

\subsection{Categorical Gradient and Surrogate Student Update}
\label{app:dm-gradient-derivation}

Let
\[
a=\operatorname{softmax}(\ell_A),
\qquad
b\in\Delta^{K-1},
\]
where $b$ is treated as fixed.
The softmax Jacobian is
\begin{equation}
J(a)
=
\frac{\partial a}{\partial \ell_A}
=
\operatorname{diag}(a)-aa^\top .
\label{eq:app-softmax-jacobian}
\end{equation}

For the forward conditional KL,
\begin{equation}
D_{\mathrm{KL}}(b\Vert a)
=
\sum_k b_k\log\frac{b_k}{a_k},
\end{equation}
we have
\begin{align}
\nabla_{\ell_A}D_{\mathrm{KL}}(b\Vert a)
&=
J(a)
\left(-\frac{b}{a}\right) \\
&=
a-b,
\label{eq:app-forward-kl-gradient}
\end{align}
where the division is element-wise and we used
$\sum_k b_k=1$.

For the reverse conditional KL, define
\[
r=\log a-\log b.
\]
Since
\[
\nabla_a D_{\mathrm{KL}}(a\Vert b)
=
r+\mathbf 1,
\]
we obtain
\begin{align}
\nabla_{\ell_A}D_{\mathrm{KL}}(a\Vert b)
&=
J(a)(r+\mathbf 1) \\
&=
J(a)r \\
&=
a\odot
\left(
r-\langle a,r\rangle\mathbf 1
\right),
\label{eq:app-reverse-kl-gradient}
\end{align}
where the second equality follows from
$J(a)\mathbf 1=0$.

Therefore, for the weighted bidirectional divergence
\begin{equation}
\mathcal D_\eta(a,b)
=
(1-\eta)D_{\mathrm{KL}}(b\Vert a)
+
\eta D_{\mathrm{KL}}(a\Vert b),
\end{equation}
its exact derivative with respect to the auxiliary logits is
\begin{equation}
\nabla_{\ell_A}\mathcal D_\eta(a,b)
=
(1-\eta)(a-b)
+
\eta\,
a\odot
\left(
r-\langle a,r\rangle\mathbf 1
\right),
\end{equation}
which gives Eq.~\ref{eq:categorical_direction}.

\paragraph{Student update.}
Categorical sampling
$\hat{x}\sim\operatorname{Cat}(\pi_\theta)$
and subsequent corruption
$x_t\sim q_t(\cdot\mid\hat{x})$
are treated as non-differentiable.
The direction $g$ is therefore computed at $x_t$, detached, and transferred to the student logits at the original source as in Eq.~\ref{eq:dm_surrogate}, giving
\begin{equation}
\nabla_\theta\widehat{\mathcal L}_{\mathrm{DM}}
=
\frac{1}{BN}
\sum_{b,n}
\left(
\frac{\partial z_{\theta,n}(\xi_b,c_b)}{\partial\theta}
\right)^{\!\top}
\operatorname{sg}(g_{b,n}).
\label{eq:app-student-surrogate-gradient}
\end{equation}
The student gradient thus flows only through its logits $z_\theta$, with the exact divergence derivative of Eq.~\ref{eq:categorical_direction} serving as a fixed per-logit direction.

\subsection{Expected-Embedding Gradient}
\label{app:expected-embedding-gradient}

Consider one token position with student logits $z$, probabilities
\[
\pi=\operatorname{softmax}(z),
\]
and fixed token embeddings $\{E_k\}_{k=1}^{K}$.
The differentiable student field used in
Eq.~\ref{eq:expected_embedding} is
\begin{equation}
h
=
\sum_{k=1}^{K}\pi_k E_k
=
\mathbb E_{x\sim\operatorname{Cat}(\pi)}[E_x].
\label{eq:app-expected-embedding}
\end{equation}

Using
\begin{equation}
\frac{\partial\pi_k}{\partial z_j}
=
\pi_k
\left(
\mathbf 1[k=j]-\pi_j
\right),
\end{equation}
the derivative of the embedding field with respect to logit $z_j$ is
\begin{align}
\frac{\partial h}{\partial z_j}
&=
\sum_k E_k
\frac{\partial\pi_k}{\partial z_j} \\
&=
\pi_j E_j
-
\pi_j\sum_k\pi_kE_k \\
&=
\pi_j(E_j-h).
\label{eq:app-expected-embedding-jacobian}
\end{align}

Hence a differentiable loss on the expected embedding field provides a well-defined gradient to the categorical student logits without differentiating through a sampled token identity.

In the adversarial branch, shared token replacement applies
\[
\widetilde h_n
=
(1-m_n)h_n+m_nE_{v_n}.
\]
For fixed sampled $(m_n,v_n)$,
\begin{equation}
\frac{\partial\widetilde h_n}{\partial z_{n,j}}
=
(1-m_n)\,
\pi_{n,j}(E_j-h_n).
\label{eq:app-augmentation-jacobian}
\end{equation}
Thus replaced positions contribute no adversarial gradient to the student, while unreplaced positions retain the expected-embedding Jacobian.

\section{Additional Experimental Details}
\label{app:exp-setup}

\subsection{Training Schedule and Optimization}
\label{app:training-stages}

We initialize both the student and the auxiliary denoiser from the released URSA-1.7B checkpoint and randomly initialize the spatiotemporal critic; the teacher remains frozen.
Both objectives are optimized jointly from the first student update: 2,000 student updates at a learning rate of $10^{-5}$, followed by 500 refinement updates at a constant $10^{-6}$.

The student and auxiliary denoiser use AdamW with $\beta=(0.9,0.95)$ and weight decay $0.01$; the discriminator uses AdamW with learning rate $2\times10^{-4}$, $\beta=(0,0.99)$, and zero weight decay.
Student and auxiliary computations use BF16, whereas the discriminator is optimized in FP32.
Training uses eight H200 GPUs with ZeRO-2, and global parameter-gradient norms are clipped at $1$.

Each GPU processes two fresh distribution-matching videos per microbatch and one independently sampled cached teacher pair for adversarial training.
Student gradients are accumulated over five microbatches before one student optimizer step.
The auxiliary denoiser and discriminator are updated once per microbatch, resulting in auxiliary-to-student and discriminator-to-student update ratios of $5{:}1$.
Thus, one student update uses 80 fresh videos and 40 cached teacher pairs across eight GPUs.

\subsection{Teacher Cache and Training Data}
\label{app:data-details}

Training prompts are truncated to a maximum text length of 320 tokens.
The 9,600 cached teacher videos are generated by URSA-1.7B with 50 sampling steps and CFG scale $7.0$.
For the shared token replacement of Eq.~\ref{eq:shared_augmentation}, we draw a replacement rate $\rho\sim\mathcal U(0,0.5)$ and replace each token position independently with probability $\rho$.

\subsection{Spatiotemporal Critic}
\label{app:critic-architecture}

The critic operates directly on raw FSQ fields of shape $d\times T\times H\times W=6\times13\times40\times64$.
All convolutional layers use spectral normalization.
The feature layers use LeakyReLU with slope $0.2$, and the three intermediate blocks use GroupNorm with 32 groups.

\begin{table}[htp]
\centering
\caption{
Spatiotemporal critic architecture.
Output shapes report latent temporal and spatial dimensions.
}
\label{tab:critic-architecture}
\small
\setlength{\tabcolsep}{4pt}
\begin{tabular}{lcccc}
\toprule
Layer & Channels & Kernel & Stride & Output $(T,H,W)$ \\
\midrule
Initial & $6\!\to\!96$
    & $(3,4,4)$ & $(1,2,2)$ & $(13,20,32)$ \\
Block 1 & $96\!\to\!192$
    & $(3,4,4)$ & $(1,2,2)$ & $(13,10,16)$ \\
Block 2 & $192\!\to\!384$
    & $(3,4,4)$ & $(2,2,2)$ & $(7,5,8)$ \\
Block 3 & $384\!\to\!384$
    & $(3,4,4)$ & $(2,2,2)$ & $(4,2,4)$ \\
Output & $384\!\to\!1$
    & $(3,3,3)$ & $(1,1,1)$ & $(4,2,4)$ \\
\bottomrule
\end{tabular}
\end{table}

The critic contains approximately $11.5$M parameters and produces 32 patch logits per video.

\section{Additional Quantitative Evaluation}
\label{app:additional-evaluation}

\subsection{Full VBench results}
\label{app:vbench_full}

Table~\ref{tab:vbench_full} lists all 16 VBench dimensions for the URSA sampling sweep and for our one-step student.
All entries use the same 16-dimension VBench protocol as Tab.~\ref{tab:main}.

\begin{table}[h]
\centering
\caption{All 16 VBench dimensions.}
\vspace{3pt}
\label{tab:vbench_full}
\small
\setlength{\tabcolsep}{3pt}
\begin{tabular}{lrrrrrrrr|r}
\toprule
 & \multicolumn{8}{c|}{URSA (teacher), steps / NFE} & Ours \\
Dimension & 1 / 2 & 2 / 4 & 4 / 8 & 8 / 16 & 16 / 32 & 24 / 48 & 32 / 64 & 50 / 100 & 1 / 1 \\
\midrule
\multicolumn{10}{l}{\textit{Summary scores}} \\
Total & 58.56 & 58.59 & 61.52 & 75.55 & 80.83 & 81.60 & 81.70 & 81.75 & 82.25 \\
Quality score & 67.05 & 67.00 & 69.15 & 78.17 & 82.25 & 82.85 & 82.89 & 82.96 & 83.68 \\
Semantic score & 24.56 & 24.93 & 31.04 & 65.10 & 75.17 & 76.63 & 76.94 & 76.88 & 76.56 \\
\midrule
\multicolumn{10}{l}{\textit{Quality dimensions}} \\
Subject consistency & 89.99 & 90.18 & 86.29 & 91.40 & 95.00 & 95.61 & 95.69 & 95.79 & 96.39 \\
Background consistency & 95.03 & 95.07 & 92.56 & 92.97 & 93.71 & 93.88 & 94.13 & 94.23 & 95.02 \\
Temporal flickering & 98.82 & 98.81 & 97.35 & 97.66 & 97.17 & 96.95 & 96.81 & 96.66 & 98.96 \\
Motion smoothness & 99.17 & 99.17 & 98.59 & 98.97 & 99.00 & 98.99 & 98.97 & 98.94 & 98.75 \\
Dynamic degree & 0.00 & 0.00 & 13.89 & 59.72 & 78.61 & 80.83 & 80.00 & 78.89 & 80.00 \\
Aesthetic quality & 29.99 & 29.93 & 37.12 & 54.65 & 61.09 & 61.76 & 61.95 & 62.10 & 60.93 \\
Imaging quality & 29.50 & 28.97 & 42.63 & 52.13 & 58.80 & 60.59 & 61.12 & 62.23 & 60.19 \\
\midrule
\multicolumn{10}{l}{\textit{Semantic dimensions}} \\
Object class & 12.42 & 12.52 & 24.51 & 80.49 & 92.23 & 94.35 & 93.80 & 92.66 & 92.26 \\
Multiple objects & 0.09 & 0.18 & 0.58 & 36.08 & 66.14 & 70.26 & 71.55 & 70.84 & 69.68 \\
Human action & 3.00 & 3.00 & 23.60 & 86.60 & 94.40 & 94.20 & 95.60 & 93.60 & 97.80 \\
Color & 75.08 & 78.86 & 64.08 & 72.94 & 77.22 & 79.51 & 79.85 & 79.80 & 83.45 \\
Spatial relationship & 1.47 & 1.56 & 6.58 & 42.86 & 58.76 & 61.70 & 60.31 & 63.18 & 53.02 \\
Scene & 1.38 & 0.58 & 7.98 & 40.87 & 48.76 & 50.04 & 51.19 & 51.22 & 54.29 \\
Appearance style & 22.36 & 22.43 & 22.19 & 23.01 & 23.46 & 23.58 & 23.66 & 23.78 & 23.35 \\
Temporal style & 8.40 & 8.35 & 11.86 & 23.79 & 25.77 & 25.88 & 25.87 & 25.84 & 25.35 \\
Overall consistency & 9.45 & 9.51 & 14.57 & 25.96 & 27.49 & 27.34 & 27.38 & 27.42 & 27.44 \\
\bottomrule
\end{tabular}
\end{table}

\subsection{VideoReward}
\label{app:videoreward}

We additionally evaluate 1,000 Koala-36M prompts used in the preference study with VideoReward~\citep{liu2026videoreward}.
As shown in Tab.~\ref{tab:videoreward}, the one-step model substantially outperforms the truncated 8- and 16-step teachers and achieves an Overall score of $0.103$, closely matching the full 50-step teacher at $0.090$.

\begin{table}[htp]
\centering
\caption{
VideoReward evaluation.
Results are measured on the 1,000 Koala-36M prompts used in the
preference study. 
VQ, MQ and TA denote visual quality, motion quality and text alignment. 
Higher is better.
}
\label{tab:videoreward}
\small
\setlength{\tabcolsep}{8pt}
\begin{tabular}{lrrrr}
\toprule
Model & VQ & MQ & TA & Overall \\
\midrule
URSA, 8 steps
& -1.315 & -0.717 & 0.340 & -1.691 \\
URSA, 16 steps
& -0.913 & -0.397 & 1.117 & -0.193 \\
URSA, 50 steps
& -0.804 & \textbf{-0.315} & 1.208 & 0.090 \\
\midrule
\textbf{Ours, 1 step}
& \textbf{-0.764}
& -0.347
& \textbf{1.214}
& \textbf{0.103} \\
\bottomrule
\end{tabular}
\end{table}

\subsection{Pairwise Preference Evaluation}
\label{app:pref-protocol}

\paragraph{Evaluation set.}
All pairwise comparisons use the 1,000 Koala-36M prompts of Sec.~\ref{sec:exp-setup}, and human and model judges see the same generated video pairs.
Each comparison has three possible outcomes: \emph{prefer teacher}, \emph{tie}, or \emph{prefer DDMD-V}.

\paragraph{Human evaluation.}
We recruit 20 human raters, and each rater evaluates 150 video pairs, yielding 3,000 individual human judgments. Videos are displayed without model identity and raters are asked the following question:

\begin{quote}
\small
``Which video looks better? Choose the video with higher visual quality and greater realism: sharpness, absence of artifacts or distortion, stable objects, plausible motion. If you genuinely cannot separate them, choose Tie.''
\end{quote}

\paragraph{Model-based evaluation.}
GPT-6 Astra and Gemini~3.8~Flash judge the same pairs with the same three outcomes and are instructed to compare overall perceptual video quality.

Each video is represented by uniformly sampled frames.
For a video of 49 frames, we select frame indices
\begin{equation}
\mathrm{round}\!\left(\frac{i\cdot48}{k-1}\right),
\qquad i=0,\dots,k-1,
\end{equation}
at the original resolution of $320\times512$.
We use $k=8$ frames per video and provide the text prompt used for generation.

\section{Additional Qualitative Evaluation}
\label{app:qual-eval}

\begin{figure}[htp]
\centering
\includegraphics[width=\textwidth]{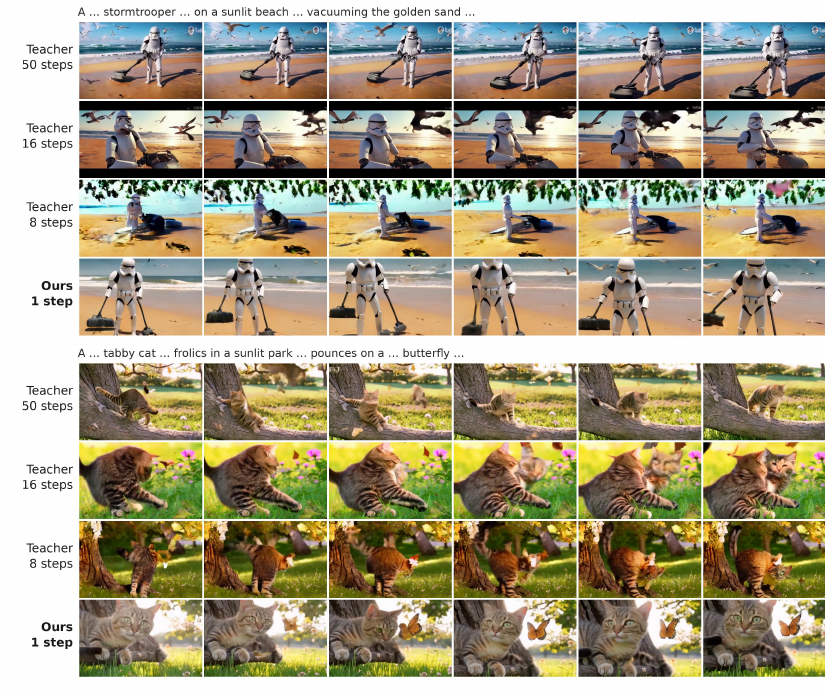}
\caption{
Rows compare the URSA teacher at 50, 16, and 8 sampling steps (100, 32, and 16 NFEs, respectively) with our one-step student at 1 NFE.
Frame indices and prompt formatting follow Fig.~\ref{fig:qual-main}. 
As the teacher sampling budget is reduced, visual structure and temporal consistency deteriorate, whereas the distilled one-step model remains close to the full 50-step reference.
The complete teacher sampling sweep, including the 4-step setting, is reported quantitatively in Tab.~\ref{tab:main}.
}
\label{fig:nfe-ladder}
\end{figure}

\begin{figure}[p]
\centering
\includegraphics[width=\textwidth,height=0.9\textheight,keepaspectratio]{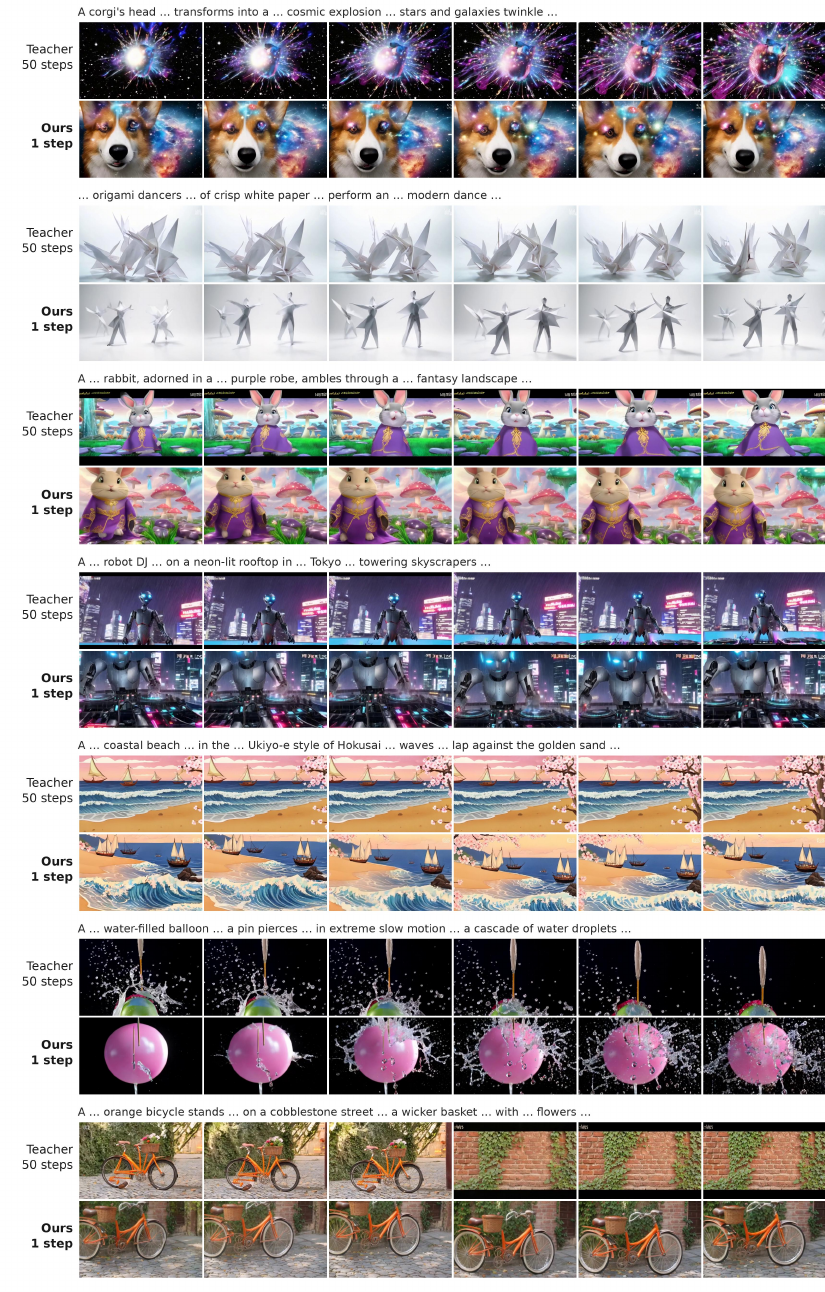}
\caption{Additional teacher-student comparisons. Per prompt, top: teacher, 50 steps (100 NFE); bottom: ours, 1 step (1 NFE). Six frames uniformly spaced over the 49-frame clip; both rows share the prompt and the seed. }
\label{fig:qual-appx}
\end{figure}

Fig.~\ref{fig:nfe-ladder} presents the teacher sampling sweep of Tab.~\ref{tab:main}, and 
Fig.~\ref{fig:qual-appx} presents seven teacher-student comparisons spanning appearance style, imaginative composition, artistic style, fluid dynamics and object identity.

\clearpage

\section{Additional Ablations}
\label{app:ablations}

\subsection{Per-Dimension Analysis of Spatiotemporal Critic Ablations}
\label{app:critic-diagnostics}

To diagnose the source of the performance degradation in the critic ablation, we report the corresponding VBench dimensions related to appearance consistency and temporal behavior.

\begin{table}[htp]
\centering
\caption{
Per-dimension analysis of the spatiotemporal critic ablation.
}
\label{tab:critic-diagnostics}
\small
\setlength{\tabcolsep}{4.5pt}
\begin{tabular}{lrrrr}
\toprule
Variant
& Total
& Subject
& Background
& Flicker
 \\
\midrule
\textbf{Full critic}
& \textbf{81.68}
& \textbf{95.77}
& \textbf{93.63}
& \textbf{96.19}
 \\
Temporal kernel $1$
& 78.78
& 89.50
& 91.04
& 94.39
\\
No critic
& 78.17
& 88.53
& 90.71
& 94.52
\\
\bottomrule
\end{tabular}
\end{table}

Removing adversarial supervision produces the largest degradation in Subject Consistency, which falls from $95.77$ to $88.53$.
Restricting the critic to temporal kernel size $1$ yields a similar pattern, with Subject Consistency decreasing to $89.50$.
Background Consistency also decreases from $93.63$ to $90.71$ and $91.04$, respectively, while Temporal Flickering drops from $96.19$ to $94.52$ and $94.39$.
The critic therefore mainly improves subject, background and temporal consistency.

\subsection{Adversarial Weight}
\label{app:abl_adv_weight}

We vary the adversarial weight while keeping all other settings fixed.

\begin{table}[htp]
\centering
\caption{
Adversarial-weight sensitivity.
}
\label{tab:abl_adv_weight}
\small
\begin{tabular}{lrrrr}
\toprule
$\lambda_{\mathrm{adv}}$ & 0 & 0.01 & \textbf{0.03} & 0.10 \\
\midrule
VBench & 78.17 & 79.45 & \textbf{81.68} & 81.28 \\
\bottomrule
\end{tabular}
\end{table}

A non-trivial adversarial signal is important: $\lambda_{\mathrm{adv}}=0.03$ improves over $0.01$ by $2.23$ points.
However, increasing the weight to $0.10$ does not improve over $0.03$, indicating that performance is not sensitive to the precise weight once the adversarial signal is sufficiently strong.

\subsection{Distribution-Matching Direction}
\label{app:abl_divergence}

Using $\mathcal D_\eta$ in Eq.~\ref{eq:conditional_divergence}, we compare forward KL ($\eta=0$), the balanced bidirectional KL
($\eta=0.5$), and reverse KL ($\eta=1$).

\begin{table}[htp]
\centering
\caption{
Distribution-matching direction.
}
\label{tab:abl_divergence}
\small
\begin{tabular}{lr}
\toprule
Direction & VBench \\
\midrule
Forward KL ($\eta=0$)   & 80.56 \\
\textbf{Balanced bidirectional KL ($\eta=0.5$, ours)} & \textbf{81.68} \\
Reverse KL ($\eta=1$)   & 81.30 \\
\bottomrule
\end{tabular}
\end{table}

Forward KL is worse than the balanced direction by $1.12$ and reverse KL by $0.38$.
We therefore use the balanced direction.

\end{document}